\pdfoutput=1

\documentclass[10pt,twocolumn,letterpaper]{article}

\providecommand{\reviewbuild}{0}
\if1\reviewbuild
  \usepackage[review]{cvpr}
\else
  \usepackage[pagenumbers]{cvpr}
\fi

\usepackage{cuted} %

\usepackage{currfile} %

\usepackage{caption} %

\makeatletter
\@ifpackageloaded{lineno}{\ifdefined\IfFormatAtLeastTF\IfFormatAtLeastTF{2025-06-01}{%
  \@ifpackagelater{lineno}{2026/03/08}{}{\@ifpackagelater{lineno}{2026/02/16}{%
    \RemoveFromHook{build/column/before}[lineno]%
    \AddToHook{build/column/after}{%
      \setbox\@outputbox\vbox to\ht\@outputbox{%
        \boxmaxdepth\@maxdepth
        \protected@write\@auxout{}{%
          \string\def\string\@LN@column{\if@firstcolumn1\else2\fi}}%
        \unvbox\@outputbox}}%
  }{}}}{}\fi}{}
\makeatother

\newcommand{\pending}[1]{\textbf{\color{blue}[Pending#1]}}

\usepackage{booktabs}
\usepackage{multirow}
\usepackage{makecell}
\usepackage{float}
\usepackage{newunicodechar}
\newunicodechar{°}{\ensuremath{^\circ}}
\usepackage{siunitx}
\usepackage{xspace}
\usepackage{microtype}

\definecolor{cvprblue}{rgb}{0.21,0.49,0.74}
\usepackage[pagebackref,breaklinks,colorlinks,allcolors=cvprblue]{hyperref}

\def\confName{ICCV}   %
\def\confYear{2027}

\newcommand{\dB}{\,dB\xspace}

\newif\iftrainonlycolmap
\trainonlycolmaptrue

\title{What Honest Evaluation Changes in Few-View Gaussian Splatting:\\Poses, Protocols and Geometry}

\author{Kunal Chavan\\
University of Massachusetts Amherst\\
{\tt\small kchavan@umass.edu}
}

\begin{document}
\hyphenpenalty=10000
\exhyphenpenalty=10000
\emergencystretch=3em
\maketitle

\begin{abstract}
Few view novel view synthesis is almost always evaluated with camera poses that COLMAP estimates from \emph{all} images of a scene, including the held out test views.
We present a controlled study of what this protocol hides.
In 4{,}244 runs on LLFF, Mip-NeRF 360 and DTU, we replace these poses with poses estimated from the training images alone, matching the initial point cloud and test time pose refinement so that only the poses differ.
With feedforward estimators (VGGT, Depth Anything 3, MASt3R), the cost of honest poses grows with the number of views although their error does not: from nothing at 3 views to $0.93$\dB at 9 LLFF views, $1.84$\dB at 9 DTU views and $3.07$\dB at 48 Mip-NeRF 360 views, and from $0.25$ to $0.50$\,mm in DTU Chamfer distance.
COLMAP on the training images alone costs at most $0.6$\dB where it registers every view, but on Mip-NeRF 360 it does so in only 1 or 2 of 7 scenes.
The usual protocol hides most of the cost: without test pose refinement it is two to four times larger, a sparse SfM initialisation flips its sign at 3 views, and scoring on a held out half of each test image removes the apparent 3 view advantage of honest poses.
Refining the training poses recovers about two thirds of it.
We release code, splits and all per run results, and recommend how few view results should be reported.
\end{abstract}

\section{Introduction}
\label{sec:intro}

\begin{figure}[t]
  \centering
  \includegraphics[width=\linewidth]{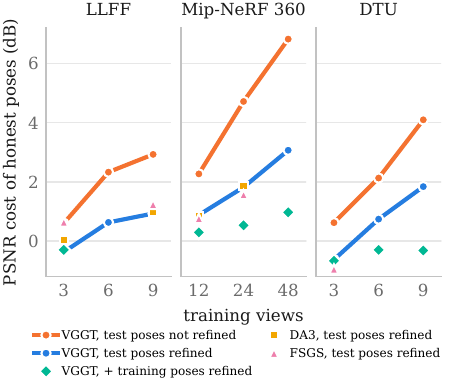}
  \caption{\textbf{The cost of feedforward honest poses grows with the number of views on three datasets, and the protocol hides most of it.}
  PSNR with reference poses (full view COLMAP; robot arm calibration on DTU) minus PSNR with VGGT poses from the training images only, both starting from the same VGGT point cloud, no depth prior.
  Orange: test cameras scored at their aligned poses. Blue: after the standard per image test pose refinement. Green: training poses also refined, for both pose sources. Yellow: Depth Anything 3 as the honest estimator. Pink: FSGS instead of our 3DGS pipeline.
  LLFF, Mip-NeRF 360 (12, 24 views) and DTU lines: three seeds; 48 views, DA3 and FSGS: seed 0. The 24 view green point comes from a separate session whose fixed pose gap is $1.78$ rather than $1.82$\dB.}
  \label{fig:pose_cost}
\end{figure}

Few view novel view synthesis trains NeRF~\cite{mildenhall2020nerf} or 3D Gaussian Splatting (3DGS)~\cite{kerbl20233dgs} on three to a few dozen images, and a large body of work adds priors and regularisers to make this work~\cite{niemeyer2022regnerf,yang2023freenerf,deng2022dsnerf,zhu2024fsgs,li2024dngaussian,xiong2023sparsegs}.
Almost all of it is evaluated in the same way: every camera, training and test, takes its pose from COLMAP~\cite{schoenberger2016sfm} run on \emph{all} images of the scene.
In a real few view capture, such as a handful of phone photos of a room, those poses do not exist, and in the benchmark they are computed with the help of the very images the method is not supposed to see.

Feedforward geometry models such as DUSt3R~\cite{wang2024dust3r}, MASt3R~\cite{leroy2024mast3r} and VGGT~\cite{wang2025vggt} now predict cameras, depth and a dense point cloud from the training images alone, and pose free methods built on them~\cite{fan2024instantsplat,jiang2025anysplat} recover the test cameras by photometric refinement at test time~\cite{fan2024instantsplat,fu2024cf3dgs}.
The two evaluation styles differ in three things at once: the \emph{pose source}, the \emph{initial point cloud}, and \emph{test pose refinement}.
How much the honest setting costs, and how much the choices around it change the answer, has not been measured.

We measure it with controls for each factor, on forward facing (LLFF~\cite{mildenhall2019llff}, 3/6/9 views), 360° (Mip-NeRF 360~\cite{barron2022mipnerf360}, 12/24/48 views) and object centric scenes with ground truth geometry (DTU~\cite{jensen2014dtu}, 3/6/9 views), with three feedforward honest pose estimators, COLMAP on the training views only, two reconstruction methods and 4{,}244 training runs.
Our findings are:
\begin{itemize}
  \item \textbf{The cost of feedforward poses grows with the number of views} (\cref{fig:pose_cost}), from slightly negative at 3 views ($-0.37$\dB on LLFF, $-0.63$\dB on DTU) to $1.84$\dB at 9 DTU views and $3.07$\dB at 48 Mip-NeRF 360 views, while the pose error does not grow. It holds in 28 of 30 scenes, for VGGT, Depth Anything 3 and MASt3R poses, for plain 3DGS and FSGS, and in DTU geometry, where the Chamfer gap grows from $0.25$ to $0.50$\,mm in every seed.
  \item \textbf{It is a property of these estimators, not of honest poses in general.} Where COLMAP on the training views registers every view, it costs $0.12$ to $0.59$\dB, and $0.46$\dB at 48 views against VGGT's $3.10$ on the same scenes. But it registers every view in only 1, 1 and 2 of 7 Mip-NeRF 360 scenes at 12, 24 and 48 views: honest poses trade coverage against accuracy.
  \item \textbf{The standard protocol hides most of it.} Without test pose refinement the cost is $2.2$ to $3.7$ times larger from 6 views up; sparse SfM initialisation makes honest poses look $1.29$\dB better at 3 views; scored on a held out half of each test image~\cite{martinbrualla2021nerfw}, part of the refinement gain turns out to be image fitting, and VGGT's apparent 3 view advantage disappears; and on DTU, image metrics and geometry disagree on which pose source wins.
  \item \textbf{Why the cost is small at few views is only partly explained, but part of it can be recovered.} VGGT's errors cost far less than random errors of the same size in degrees; we test and reject two explanations, and image space error predicts the cost better but not fully. Refining the training poses recovers about two thirds of the cost on Mip-NeRF 360 and all of it in PSNR (not in geometry) on DTU.
\end{itemize}
We do not propose a new method. The contributions of this work can be summarised as:
(i) a controlled measurement that separates pose source, initialisation and test pose refinement, from 3 to 48 views;
(ii) evidence that the cost belongs to feedforward estimators and that the standard protocol hides most of it;
(iii) six reporting practices, an honest baseline recipe, and the released code, splits and per run results.
We report the results that count against our initial hypotheses as plainly as the rest: with FSGS, and on the held out half of the test images, COLMAP poses win at 3 LLFF views; and the feedforward AnySplat~\cite{jiang2025anysplat} ranks below per scene optimisation under every protocol, so it gives no evidence that the protocol changes rankings for feedforward models; and our prediction that InstantSplat would gain from longer training failed.

\section{Related work}
\label{sec:related}

\paragraph{Few view radiance fields.}
Early few view NeRFs regularise geometry and appearance from unseen viewpoints~\cite{niemeyer2022regnerf}, restrict the frequency content of the input encoding~\cite{yang2023freenerf}, or supervise depth with sparse SfM points~\cite{deng2022dsnerf}.
3DGS~\cite{kerbl20233dgs} overfits badly with few views, and its few view variants add monocular depth with scale invariant losses: FSGS~\cite{zhu2024fsgs} and SparseGS~\cite{xiong2023sparsegs} use a Pearson correlation between rendered and predicted depth, and DNGaussian~\cite{li2024dngaussian} normalises depth globally and locally.
All of these report results with poses from COLMAP on the full image set; DNGaussian, for example, uses the poses shipped with LLFF.
Our depth prior study uses the same kind of losses, but measures them under both protocols and at several view counts.

\paragraph{Pose free and joint pose optimisation.}
BARF~\cite{lin2021barf} refines poses jointly with a NeRF from a coarse start, and CF-3DGS~\cite{fu2024cf3dgs} grows a 3DGS scene frame by frame from video without COLMAP.
InstantSplat~\cite{fan2024instantsplat} initialises 3DGS from a DUSt3R/MASt3R point cloud of the sparse inputs and optimises poses jointly with the Gaussians.
These methods score novel views after optimising each test camera against its test image with the scene frozen, which removes the frame mismatch between estimated and reference cameras.
We adopt the same test time refinement for \emph{every} pose source, report scores before and after it, and audit it on held out image halves, following NeRF-W's protocol for per image appearance codes~\cite{martinbrualla2021nerfw} (\cref{sec:audit}).

\paragraph{Feedforward geometry and splatting.}
DUSt3R~\cite{wang2024dust3r} and MASt3R~\cite{leroy2024mast3r} regress pointmaps from image pairs; VGGT~\cite{wang2025vggt} predicts cameras, depth maps with confidence, and point maps from any number of views in one forward pass, and Depth Anything 3~\cite{lin2026depthanything3} recovers depth and pose from any views.
AnySplat~\cite{jiang2025anysplat} predicts Gaussians and cameras directly from unposed images.
We use VGGT as the honest pose, depth and initialisation source because it provides all three from the training images, together with a confidence map.

\paragraph{Evaluation practice.}
The standard few view splits (every eighth image held out, training views spread evenly over the rest) come from RegNeRF~\cite{niemeyer2022regnerf} and are used by FSGS and DNGaussian.
Only a few works question the pose protocol itself.
SPARF~\cite{truong2023sparf} trains few view NeRFs from noisy poses and refines the test poses of every method, fixed pose baselines included.
SPARS3R~\cite{tang2025spars3r} calls dense view calibration poses unrealistic in sparse settings, notes that aligning to ground truth test poses uses information not available in practice, and also refines test poses for all methods.
Feedforward NoPoSplat~\cite{ye2025noposplat} optimises each target pose against frozen Gaussians, and Gaussian Scenes~\cite{paul2025gaussianscenes} notes that posed quality does not carry over to the pose free setting.
With dense views, VGGT-X~\cite{liu2025vggtx} finds COLMAP free 3DGS about 1\dB behind COLMAP initialised 3DGS on Mip-NeRF 360, and Zaouali \etal~\cite{zaouali2026vggtsparse} build pose free sparse view 3DGS on VGGT but compare only with other pose free methods.
These works adopt one protocol or compare whole pipelines; we are not aware of work that measures how the cost of honest (here feedforward) poses changes with the number of views, or that separates it from the initial point cloud and from test time refinement with matched controls.

\section{Problem setup and protocols}
\label{sec:protocol}

\paragraph{Problem formulation.}
A scene has images $\mathcal{I}$, split into $N$ training views $\mathcal{T}_N$ and test views $\mathcal{V}$.
A reconstruction method takes $\mathcal{T}_N$, training cameras $P$ and initial points $X$, and is scored by PSNR on $\mathcal{V}$.
Reference cameras $P^{\text{ref}}$ come from SfM on all of $\mathcal{I}$ (or calibration); an honest estimator $E$ sees only $\mathcal{T}_N$ and returns cameras $P^{E}$ and points $X^{E}$.
We measure
\begin{equation}
  \Delta_E(N) = \mathrm{PSNR}\big(P^{\text{ref}}, X^{E}\big) - \mathrm{PSNR}\big(P^{E}, X^{E}\big),
  \label{eq:cost}
\end{equation}
with $X^{E}$ moved into the reference frame for the first term, so that only the cameras differ; the protocols below define each term.

\paragraph{Splits.}
Images are sorted by name, every eighth image is held out for testing, and $N$ training views are taken at evenly spaced positions among the rest~\cite{niemeyer2022regnerf}.
Every run reads its split from a stored file, so all settings use exactly the same images.

\paragraph{Leaky protocol (reference poses).}
Training and test cameras take their intrinsics and poses from COLMAP run on all images of the scene, as distributed with the datasets; on DTU they come from the robot arm calibration, which is exact rather than leaky but plays the same role.
By default the Gaussians start from the SfM points seen by at least two training views (``SfM init''); points seen only by test views are excluded, which is already stricter than starting from all SfM points.
Test views are rendered at their COLMAP poses, which live in the same frame as the training cameras.

\paragraph{Honest protocol (VGGT poses).}
VGGT~\cite{wang2025vggt} is run once on the $N$ training images only (resized to a 518 pixel longest side, both sides multiples of 14, no crop).
Its cameras become the training cameras, its intrinsics are rescaled to the training resolution, and the Gaussians start from its unprojected depth maps (pixels below the 30th confidence percentile dropped, at most 100{,}000 points; ``VGGT init'').
No full view information enters training.
For evaluation, the reference test cameras must be expressed in VGGT's frame.
We fit a similarity transform $(s, R, t)$ between the COLMAP and VGGT training cameras and apply it to the COLMAP test cameras.
Because three forward facing cameras can be nearly collinear, a centres only Umeyama fit is ill posed; we take $R$ as the projection onto $SO(3)$ of the summed relative rotations $\sum_i R_i^{\text{vggt}} (R_i^{\text{colmap}})^\top$ and $s$ from the ratio of camera centre spreads.
Test cameras use VGGT's mean focal length.
The same transform gives the pose error we report: the mean rotation error of the training cameras after alignment, and the camera centre error relative to the largest distance of a camera from the centroid.

\paragraph{Test pose refinement.}
Following pose free methods~\cite{fan2024instantsplat,fu2024cf3dgs}, each test camera is refined against its own test image with the Gaussians frozen: an $\mathfrak{se}(3)$ correction optimised with Adam for 200 steps (learning rate $2\times10^{-3}$, decayed exponentially to 1\%), on the training photometric loss, keeping the lowest loss pose.
Unlike most comparisons, we apply this refinement to \emph{every} pose source, COLMAP included, and store the score both before and after it.
Under COLMAP poses refinement changes PSNR by at most $0.15$\dB at fixed training poses (\cref{tab:controls_full}), so applying it to both protocols takes nothing away from the leaky one.

\paragraph{Split image audit.}
Refining a test camera against its own test image can fit image content instead of correcting the camera.
Following NeRF-W's protocol for per image appearance codes~\cite{martinbrualla2021nerfw}, we also refine each test pose on one half of the test image and score the other half, then swap halves and average (``held out''); ``seen'' scores the full image refined pose on the same halves, ``none'' the unrefined pose.
The share of the refinement gain that survives on the held out half, $(\text{held out}-\text{none})/(\text{seen}-\text{none})$, tells how much of it is a camera correction.

\paragraph{Controlled pose perturbation.}
To place VGGT's error on a known scale, we perturb COLMAP's training cameras (with the VGGT point cloud in the COLMAP frame) by a fixed rotation ($0.1°$, $0.3°$, $1°$), translation (1\% or 3\% of the camera spread) or focal error (2\%), independently per camera, and treat them exactly like estimated poses: the test cameras are mapped through the fitted similarity transform and refined.
A \emph{correlated} variant gives every camera an error of the same size but lets neighbouring cameras' errors agree.

\paragraph{Controlling the initialisation.}
The two protocols differ in two ways at once: the poses and the initial points.
To separate them we add a control in which COLMAP poses start from the \emph{same} VGGT point cloud, moved into the COLMAP frame with the similarity transform between the training cameras (``COLMAP poses, VGGT init'').
The PSNR difference between this control and the honest protocol is the \emph{cost of honest poses} from that estimator, $\Delta_E(N)$ in \cref{eq:cost}.

\paragraph{Training pose refinement.}
As an ablation, the training cameras can be refined jointly with the Gaussians: each camera except the first (which anchors the frame) carries an $\mathfrak{se}(3)$ correction whose translation is expressed in units of the training camera extent, so one learning rate ($10^{-4}$ by default) means the same in every scene.
We apply it to both pose sources.
Since the refined training cameras move the scene's frame, the test cameras are reanchored on the refined training cameras with the same similarity fit before evaluation.

\paragraph{Metrics.}
PSNR, SSIM~\cite{wang2004ssim} and LPIPS (VGG)~\cite{zhang2018lpips} on all test views, averaged over the scenes of a dataset within each seed; we report the mean over three seeds where available, otherwise seed 0 (the seed spread of a scene averaged PSNR is at most $0.11$\dB in every cell run with three seeds).
On DTU, image metrics are computed inside the object masks, as in the few view literature, and geometry is scored with the official DTU protocol (as reimplemented by DTUeval-python): the Gaussians are rendered from all 49 cameras, opaque pixels are backprojected, and accuracy, completeness and Chamfer distance (their mean, in mm) are computed on the 13 scans whose table plane files are available.

\section{Experimental setup}
\label{sec:setup}

\paragraph{Datasets.}
\emph{LLFF}~\cite{mildenhall2019llff}: eight forward facing scenes at 1/8 resolution ($504\times378$), 3, 6 and 9 training views; the raw downsampled images are used as pinhole images, as in the published protocol.
\emph{Mip-NeRF 360}~\cite{barron2022mipnerf360}: the seven public scenes (bicycle, bonsai, counter, garden, kitchen, room, stump) at 1/8 resolution, undistorted and cropped to the valid region, 12 and 24 training views (48 in one extra experiment) and 16 to 39 test views per scene.
We use more views on Mip-NeRF 360 because 3 views of a 360° capture barely overlap.
\emph{DTU}~\cite{jensen2014dtu}: the 15 scans and the train/test split of RegNeRF~\cite{niemeyer2022regnerf} (3, 6 or 9 training views, 25 test views) at $400\times300$, with the robot arm calibration as reference poses.

\paragraph{Implementation.}
All runs use gsplat~\cite{ye2025gsplat} (version 1.5.3) with its default densification strategy: 10k iterations, spherical harmonics up to degree 3, the 3DGS loss $(1-\lambda)\mathcal{L}_1 + \lambda\,\mathcal{L}_{\text{D-SSIM}}$ with $\lambda=0.2$, densification every 100 steps from step 500 to step 5{,}000 (gradient threshold $2\times10^{-4}$), and an opacity reset every 3{,}000 steps.
gsplat 1.5.3 never triggers its own opacity reset because of an operator precedence bug, so the training loop resets opacity itself; without this the full view LLFF fern scene reached only $20.3$\dB instead of $25.7$\dB in our sanity check.
As a further check, plain 3DGS with COLMAP poses scores $15.53\pm0.20$\dB at 3 LLFF views without test pose refinement, in line with the $15.52$\dB reported for 3DGS by DNGaussian~\cite{li2024dngaussian}.

\paragraph{Depth priors.}
All depth losses are added with the same weight $\lambda=0.05$ and use only pixels that the current render covers (rendered opacity above $0.5$).
\begin{itemize}
  \item \textbf{mono}: relative inverse depth from Depth Anything V2 Large~\cite{yang2024depthanythingv2}, compared to the rendered inverse depth with a Pearson correlation loss, which is invariant to the unknown scale and shift~\cite{zhu2024fsgs,xiong2023sparsegs}.
  \item \textbf{VGGT depth}: VGGT's depth maps for the training views, with an $\mathcal{L}_1$ loss normalised by the mean prior depth. Under VGGT poses prior and cameras share one frame, so no alignment is applied; under COLMAP poses the prior is aligned to the render with a per image least squares scale and shift.
  \item \textbf{VGGT depth, confidence weighted}: the same loss with per pixel weights from VGGT's confidence, ramping linearly from 0 at the 20th to 1 at the 80th confidence percentile of each image.
\end{itemize}

\paragraph{Other methods.}
\emph{FSGS}~\cite{zhu2024fsgs} (official code, its published 10k iteration settings) receives exactly our training images, cameras and VGGT initial point cloud and is scored by our evaluator.
\emph{AnySplat}~\cite{jiang2025anysplat}, a feedforward model that predicts Gaussians and cameras from the training images, is honest by construction; it receives aspect preserving inputs and is scored with the same camera mapping and test pose refinement, on its own white background.
\emph{InstantSplat}~\cite{fan2024instantsplat} is run at its published 1{,}000 iteration setting and at 10{,}000 iterations.

\paragraph{Grid.}
On LLFF and Mip-NeRF 360 each setting runs 11 cells: \{COLMAP poses with SfM init, COLMAP poses with VGGT init, VGGT poses\} crossed with the priors (COLMAP with SfM init only with no prior, mono and confidence weighted VGGT depth), plus training pose refinement at LLFF 3 views and Mip-NeRF 360 12 and 24 views, all with three seeds.
Further experiments, all at seed 0 unless stated, with settings and rejection criteria fixed in the repository before they ran: Depth Anything 3 (\texttt{DA3-GIANT-1.1})~\cite{lin2026depthanything3} and MASt3R~\cite{leroy2024mast3r} (LLFF 3/9, Mip-NeRF 360 12/24) as further honest sources, each with its own matched control; Mip-NeRF 360 at 48 views (matched control, training pose refinement, split audit); a depth loss weight sweep $\lambda\in\{0.0125,\dots,3.2\}$ at 3 LLFF views (three seeds) and $\lambda\in\{0.05,\dots,3.2\}$ at 12 Mip-NeRF 360 views; the split image audit and the matched controls retrained at every setting (three seeds at LLFF 3/9 and Mip-NeRF 360 12/24); the pose perturbations at every LLFF and Mip-NeRF 360 setting; DTU with both pose sources and training pose refinement (three seeds; Chamfer of the fixed pose runs for seed 0 only) and the monocular prior; inverted and shuffled confidence weights; FSGS at LLFF 3/9, Mip-NeRF 360 12/24 and DTU 3; AnySplat everywhere; and the honest recipe of \cref{sec:baselines}.
As a nonlearned honest source we run COLMAP on the training views only (pycolmap, exhaustive matching, one shared pinhole camera; seed 0), initialised with VGGT's depth unprojected through its cameras, so that only poses and focal length differ from the VGGT cell; a scene where not every training view registers counts as a failure.
In total the paper uses 4{,}244 training runs of our pipeline, FSGS and AnySplat (2{,}011 in earlier sessions, 2{,}233 in the last), plus 44 InstantSplat runs; retrained cells reproduce the earlier sessions within $0.13$\dB.

\section{Results}
\label{sec:results}

\subsection{The cost of feedforward poses grows with the number of views}
\label{sec:cost}

\begin{table}[t]
  \centering
  \small
  \setlength{\tabcolsep}{3.2pt}
  \resizebox{\linewidth}{!}{\begin{tabular}{@{}lc ccc cc@{}}
    \toprule
    & VGGT & \multicolumn{3}{c}{PSNR (test poses refined)} & \multicolumn{2}{c}{Cost of VGGT poses} \\
    \cmidrule(lr){3-5}\cmidrule(l){6-7}
    Setting & rot.\,err. & \makecell{Ref.\ poses\\SfM init} & \makecell{Ref.\ poses\\VGGT init} & \makecell{VGGT\\poses} & refined & \makecell{not\\refined} \\
    \midrule
    LLFF 3v  & 0.20° & 15.89 & 16.80 & \textbf{17.17} & $-0.37$ & 0.60 \\
    LLFF 6v  & 0.25° & 20.19 & \textbf{20.67} & 20.04 & 0.63 & 2.33 \\
    LLFF 9v  & 0.23° & 22.13 & \textbf{22.54} & 21.61 & 0.93 & 2.93 \\
    360 12v  & 0.77° & 18.07 & \textbf{18.30} & 17.42 & 0.88 & 2.27 \\
    360 24v  & 0.65° & \textbf{22.53} & 22.15 & 20.33 & 1.82 & 4.72 \\
    360 48v$^\ast$ & 0.62° & n/a & \textbf{25.12} & 22.06 & 3.07 & 6.83 \\
    \midrule
    DTU 3v & 0.32° & n/a & 19.59 & \textbf{20.22} & $-0.63$ & 0.62 \\
    DTU 6v & 0.33° & n/a & \textbf{21.93} & 21.19 & 0.74 & 2.13 \\
    DTU 9v & 0.31° & n/a & \textbf{25.49} & 23.65 & 1.84 & 4.10 \\
    \bottomrule
  \end{tabular}}
  \caption{\textbf{Pose source \vs initialisation \vs test pose refinement}, no depth prior, PSNR in dB (mean over scenes; three seeds, $^\ast$seed 0, whose 24 view cost is $1.78$\dB; DTU masked).
  Reference poses: full view COLMAP, on DTU the robot arm calibration (no SfM init exists there, and none was run at 48 views).
  Cost of VGGT poses: reference poses with VGGT init minus VGGT poses (same initial points).
  Rotation error: VGGT training cameras against the reference, mean over scenes.}
  \label{tab:controls}
\end{table}

\begin{figure}[t]
  \centering
  \includegraphics[width=\linewidth]{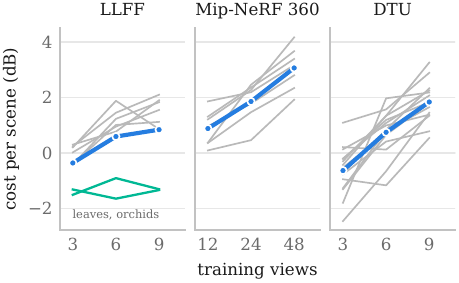}
  \caption{\textbf{Per scene cost of honest poses} (matched init, no prior, test poses refined; seed 0 at LLFF 6 and 360 48 views, otherwise three seeds). Gray: scenes; blue: mean; aqua: LLFF leaves and orchids, the only scenes where it does not grow.}
  \label{fig:per_scene}
\end{figure}

VGGT's training cameras are within $0.20°$ to $0.25°$ of COLMAP on LLFF, $0.62°$ to $0.77°$ on Mip-NeRF 360 and about $0.32°$ of the calibration on DTU, on average, and more views do not make them worse (\cref{tab:controls}; per scene values in the appendix).

The cost of these poses grows with the number of views on all three datasets (\cref{tab:controls}, \cref{fig:pose_cost}).
At 3 views, where most few view papers report, it is slightly negative ($-0.37$\dB on LLFF, $-0.63$\dB on DTU); at 9 views it is $0.93$ and $1.84$\dB, and on Mip-NeRF 360 it grows from $0.88$\dB at 12 views to $1.82$ at 24 and $3.07$ at 48 (seed 0; $6.83$\dB without test pose refinement).
The growth is not driven by a few scenes (\cref{fig:per_scene}): the cost grows with views in 28 of the 30 scenes, including all 15 DTU scans and all 7 Mip-NeRF 360 scenes, each of which grows again from 24 to 48 views.
The two exceptions, LLFF leaves and orchids, have a negative cost at every view count and the largest focal differences between VGGT and COLMAP ($11\%$, $15\%$).
The opposite failure also occurs: on fern at 9 views VGGT's cameras are the most accurate on LLFF ($0.08°$, $0.49$\,px) and still cost $2.2$\dB, the largest LLFF cost (\cref{sec:failure}).
Since the pose error stays the same, we read this as a resolution effect: with few views the reconstruction is blurry enough to hide a small pose error, and as more views sharpen it, the same error becomes the limit.
\Cref{sec:why} tests this directly.
\iftrainonlycolmap
\begin{table}[t]
  \centering
  \small
  \setlength{\tabcolsep}{2.6pt}
  \resizebox{\linewidth}{!}{\begin{tabular}{@{}lc cc cc cc cc@{}}
    \toprule
    & & \multicolumn{2}{c}{rot.\,err.} & \multicolumn{2}{c}{Cost, refined} & \multicolumn{2}{c}{Cost, not refined} & \multicolumn{2}{c}{Cost, held out half} \\
    \cmidrule(lr){3-4}\cmidrule(lr){5-6}\cmidrule(lr){7-8}\cmidrule(l){9-10}
    Setting & Registered & CT & VGGT & CT & VGGT & CT & VGGT & CT & VGGT \\
    \midrule
    LLFF 3v & 7/8 & 0.24° & 0.18° & 0.15 & 0.04 & 1.07 & 1.02 & 0.19 & 0.42 \\
    LLFF 6v & 7/8 & 0.22° & 0.26° & 0.13 & 0.81 & 1.96 & 2.66 & 0.15 & 1.34 \\
    LLFF 9v & 8/8 & 0.33° & 0.23° & 0.59 & 0.87 & 2.94 & 2.90 & 0.66 & 1.46 \\
    LLFF 9v$^\dagger$ & 7/8 & 0.22° & 0.23° & 0.12 & 1.17 & 2.72 & 3.36 & 0.23 & 1.77 \\
    360 12v & 1/7 & 0.56° & 0.30° & 0.45 & 0.96 & 2.32 & 1.76 & 0.60 & 1.16 \\
    360 24v & 1/7 & 0.12° & 0.31° & 0.12 & 1.81 & 2.22 & 4.10 & 0.11 & 1.90 \\
    360 48v & 2/7 & 0.18° & 0.45° & 0.46 & 3.10 & 3.90 & 6.55 & 0.67 & 3.55 \\
    \bottomrule
  \end{tabular}}
  \caption{\textbf{COLMAP on the training views only (CT) \vs VGGT}, seed 0, on the scenes where CT registered every training view (Registered), against the reference poses with the same VGGT init; PSNR cost in dB. $^\dagger$Without LLFF leaves, whose 9 view CT reconstruction is broken (relative centre error $1.36$); this exclusion was decided after the run. With training pose refinement at 48 views the costs are $-0.18$ (CT) and $0.74$\dB (VGGT).}
  \label{tab:colmaptrain}
\end{table}

\emph{Is the cost specific to feedforward poses?}
The obvious nonlearned honest source is COLMAP run on the training images alone (\cref{tab:colmaptrain}).
It often fails in this regime: it registered every view in 7, 7 and 8 of 8 LLFF scenes at 3, 6 and 9 views, but in only 1 of 7 Mip-NeRF 360 scenes at 12 and 24 views and 2 of 7 at 48, against our prediction that it would register every 360 scene at 24 and 48 views.
Where it succeeds, its cost after test pose refinement stays small and does not grow: $0.12$ to $0.59$\dB, and $0.46$\dB at 48 views against VGGT's $3.10$\dB on the same two scenes.
This falls under the reading we fixed before the run (at most $0.5$\dB at 48 views): the growing cost we measure is that of the feedforward estimators, and it matters where SfM on the training views fails, which on 360° scenes is most of the time.
The 360 numbers rest on one or two scenes that are probably the easiest ones, so they support no general claim.
The protocol point holds for CT too: without test pose refinement it still costs $2.0$ to $3.9$\dB from 6 views up.
\fi
The trend does not depend on the estimator or the method (\cref{tab:robust} in the appendix): Depth Anything 3, whose poses are more accurate on Mip-NeRF 360 ($0.42°$ \vs $0.65°$ at 24 views), gives the same costs; MASt3R's cost grows from $-1.04$ to $0.17$\dB (LLFF 3 to 9 views) and from $0.48$ to $1.71$\dB (360, 12 to 24); and FSGS shows the same growth with views and an about threefold larger cost without test pose refinement.
It also holds in geometry: on DTU, VGGT poses give a worse Chamfer distance by $0.25$, $0.33$ and $0.50$\,mm at 3, 6 and 9 views (\cref{tab:dtu}; three seeds, each seed within $0.03$\,mm of the mean).
The one result that does not transfer is the sign at 3 LLFF views: with FSGS, COLMAP poses win by $0.64$\dB, so ``honest poses are free at 3 views'' is specific to our pipeline on LLFF; on DTU it holds for both methods.

\subsection{Does test pose refinement correct the camera?}
\label{sec:audit}

\begin{table}[t]
  \centering
  \small
  \setlength{\tabcolsep}{3.5pt}
  \resizebox{\linewidth}{!}{\begin{tabular}{@{}l ccc c c c@{}}
    \toprule
    & \multicolumn{4}{c}{VGGT poses} & Ref.\ poses & \\
    \cmidrule(lr){2-5}\cmidrule(lr){6-6}
    Setting & seen & held out & none & kept & held out \vs none & \makecell{Cost,\\held out} \\
    \midrule
    LLFF 3v & 17.34 & 16.66 & 16.18 & 42\% & $-0.09$ & 0.06 \\
    LLFF 6v & 20.15 & 19.37 & 18.26 & 59\% & $-0.14$ & 1.12 \\
    LLFF 9v & 21.78 & 20.90 & 19.57 & 60\% & $-0.18$ & 1.43 \\
    360 12v & 17.65 & 17.15 & 16.11 & 68\% & $-0.09$ & 1.26 \\
    360 24v & 20.55 & 19.86 & 17.46 & 78\% & $-0.17$ & 2.43 \\
    360 48v$^\ast$ & 22.29 & 21.42 & 18.33 & 78\% & $-0.25$ & 3.70 \\
    DTU 3v  & 20.95 & 20.79 & 19.73 & 87\% & $-0.23$ & $-0.51$ \\
    DTU 6v  & 22.01 & 21.76 & 20.50 & 83\% & $-0.07$ & 1.05 \\
    DTU 9v  & 24.45 & 24.03 & 21.99 & 83\% & $-0.01$ & 2.63 \\
    \bottomrule
  \end{tabular}}
  \caption{\textbf{Split image audit of test pose refinement} (PSNR on image halves; three seeds, $^\ast$seed 0, DTU seed 0). Seen: pose refined on the full image; held out: refined on the other half; none: not refined. Kept: share of the refinement gain that survives on the held out half. Cost, held out: reference poses minus VGGT poses, both held out.}
  \label{tab:audit}
\end{table}

Test pose refinement is what makes honest poses look cheap, so we ask how much of its gain is a camera correction (\cref{tab:audit}).
For VGGT poses most of it is: 59 to 87\% survives on the held out half from 6 views up.
At 3 LLFF views only 42\% survives, below the 50\% we had fixed in advance as the bar, and the honest pose advantage there disappears on the held out half ($16.66$ \vs $16.72$\dB for reference poses).
For reference poses refinement gains at most $0.17$\dB on the seen half, and on the held out half it is below the unrefined score in every setting, so that small gain is image fitting.
On the held out half the cost of honest poses is \emph{larger} than with full image refinement from 6 views up ($1.12$ to $2.63$\dB), so the trend of \cref{sec:cost} is, if anything, understated by the standard protocol.

\subsection{Evaluation choices change conclusions}
\label{sec:flips}

\begin{figure}[t]
  \centering
  \IfFileExists{figures/dtu_qual.pdf}{\includegraphics[width=\linewidth]{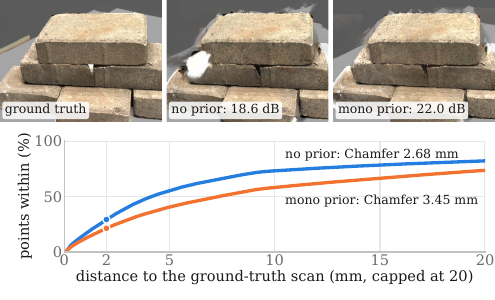}}{\fbox{\parbox[c][0.42\linewidth][c]{0.95\linewidth}{\centering\pending{: DTU scan34 renders and error coloured points}}}}
  \caption{\textbf{Better images, worse geometry} (DTU scan34, 3 views, VGGT poses; median PSNR gain of the mono prior). Top: one test view, masked PSNR. The prior adds $1.65$\dB over the scan, but fewer points lie near the ground truth (bottom: share of points within a distance; $29\%$ \vs $21\%$ within 2\,mm).}
  \label{fig:dtu_qual}
\end{figure}

\begin{table}[t]
  \centering
  \small
  \setlength{\tabcolsep}{3.5pt}
  \resizebox{\linewidth}{!}{\begin{tabular}{@{}l ccc ccc@{}}
    \toprule
    & \multicolumn{3}{c}{PSNR (masked) $\uparrow$} & \multicolumn{3}{c}{Chamfer (mm) $\downarrow$} \\
    \cmidrule(lr){2-4}\cmidrule(l){5-7}
    DTU & 3v & 6v & 9v & 3v & 6v & 9v \\
    \midrule
    Reference poses, no prior & 19.59 & 21.93 & 25.49 & 3.44 & 3.10 & 2.88 \\
    VGGT poses, no prior & 20.22 & 21.19 & 23.65 & 3.69 & 3.43 & 3.38 \\
    Reference poses, mono prior & 22.43 & \textbf{25.55} & \textbf{28.69} & 3.98 & 3.60 & 3.19 \\
    VGGT poses, mono prior & \textbf{22.70} & 24.50 & 25.69 & 4.18 & 3.85 & 3.61 \\
    \midrule
    FSGS, reference / VGGT poses & 20.36 / 21.30 & n/a & n/a & 4.46 / 4.72 & n/a & n/a \\
    VGGT, training poses refined & 20.49 & 22.34 & 26.08 & 3.68 & 3.50 & 3.48 \\
    Honest recipe (\cref{sec:baselines}) & 22.94 & 23.69 & 26.24 & \textbf{3.10} & \textbf{2.98} & \textbf{2.62} \\
    AnySplat & 19.71 & 19.91 & 20.34 & 3.90 & 4.26 & 4.16 \\
    \bottomrule
  \end{tabular}}
  \caption{\textbf{Image quality and geometry disagree on DTU.} PSNR inside the object masks, test poses refined; Chamfer distance over the 13 scans with table plane files. Bold: best of the first four rows (PSNR) or of all rows (Chamfer). First five rows: three seeds (every Chamfer difference has the same sign in every seed); FSGS, recipe and AnySplat: seed 0.}
  \label{tab:dtu}
\end{table}

Each of the following choices, rarely stated in few view papers, changes which of two settings wins:
\begin{enumerate*}[label=(\roman*)]
  \item \emph{Test pose refinement.} Without it, honest poses cost $0.60$\dB at 3 LLFF views instead of gaining $0.37$, and from 6 views up the cost is $2.2$ to $3.7$ times larger (\cref{tab:controls}).
  \item \emph{Initialisation.} With COLMAP's sparse SfM points, VGGT poses look $1.29$\dB better at 3 LLFF views ($15.89$ \vs $17.17$); the matched control attributes $0.91$\dB of this to VGGT's dense point cloud. At 24 Mip-NeRF 360 views the order reverses, because the SfM points are dense enough ($22.53$ \vs $22.15$), and against this best leaky setup the cost of honest poses is $2.20$ rather than $1.82$\dB.
  \item \emph{Full or held out image.} Scored on the held out half, the honest pose advantage at 3 LLFF views disappears (\cref{sec:audit}).
  \item \emph{Image metrics or geometry} (\cref{tab:dtu}). At 3 DTU views VGGT poses win in PSNR ($+0.63$\dB) but lose in Chamfer ($+0.25$\,mm). The monocular prior adds $2.0$ to $3.6$\dB of PSNR but makes Chamfer worse with both pose sources at every view count and in every seed, by $0.24$ to $0.53$\,mm. FSGS scores higher than our 3DGS in PSNR but has worse geometry.
\end{enumerate*}
Across the earlier tables, a script that varies one evaluation choice at a time finds 14 such flips among 46 comparisons (\texttt{docs/results/protocol\_flips.md} in the repository).
Absolute DTU accuracy (5 to 7\,mm) is high because of floaters, so the geometry comparisons are relative.

\subsection{Why do VGGT's pose errors cost so little?}
\label{sec:why}

\begin{figure}[t]
  \centering
  \includegraphics[width=\linewidth]{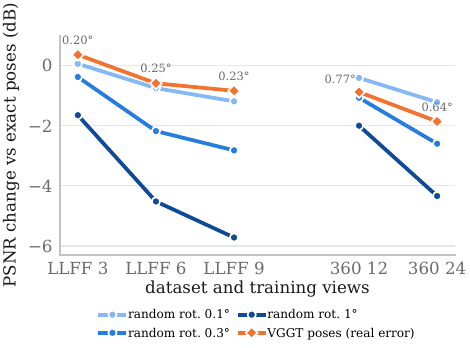}
  \caption{\textbf{Random pose errors cost much more than VGGT's.} PSNR change \vs exact COLMAP poses when each training camera gets an independent random rotation error (blue, nominal size; measured after alignment $0.09°$ to $1.0°$), against VGGT's honest poses (orange, labelled with their measured rotation error). Same VGGT initial points, test poses refined, seed 0.}
  \label{fig:noise}
\end{figure}

The controlled perturbations confirm that the same error costs more with more views (\cref{fig:noise}): a random $0.3°$ rotation error costs $0.38$, $2.18$ and $2.82$\dB at 3, 6 and 9 LLFF views and $1.07$ and $2.60$\dB at 12 and 24 Mip-NeRF 360 views.
Training pose refinement recovers most of an injected error ($4.34\to1.73$\dB for $1°$ at 24 views).
But VGGT's errors cost far less than random errors of their size: at 9 LLFF views its $0.23°$ error costs $0.84$\dB, less than a random $0.1°$ error ($1.19$\dB), and at 24 Mip-NeRF 360 views its $0.64°$ error costs less than a random $0.3°$ one ($1.86$ \vs $2.60$\dB).

Two explanations fixed in advance are rejected (\cref{sec:why_tests}): agreement between cameras explains only a shared focal error, which is nearly free, and agreement between VGGT's poses and its initial point cloud leaves the cost of injected errors unchanged ($3.41\to3.32$\dB at 9 LLFF views).
A post hoc predictor, the epipolar error of COLMAP's feature tracks in pixels, ranks the cost far better than rotation in degrees (Spearman $\rho=0.63$ to $0.83$ \vs $0.05$ to $0.58$) but still overestimates VGGT's cost.
So VGGT's low cost is only partly explained; what the experiments do show is that pose error in degrees is a poor predictor of reconstruction quality.

\subsection{Refining the training poses}
\label{sec:poseopt}

\begin{table}[t]
  \centering
  \small
  \setlength{\tabcolsep}{3.5pt}
  \resizebox{\linewidth}{!}{\begin{tabular}{@{}ll cc cc c@{}}
    \toprule
    & & \multicolumn{2}{c}{Ref.\ poses, VGGT init} & \multicolumn{2}{c}{VGGT poses} & \\
    \cmidrule(lr){3-4}\cmidrule(lr){5-6}
    Setting & Prior & fixed & refined & fixed & refined & Gap \\
    \midrule
    LLFF 3v & none & 16.78 & 17.10 & 17.04 & 17.40 & $-0.26\to-0.30$ \\
    360 12v & none & 18.31 & 18.40 & 17.44 & 18.11 & $0.87\to0.29$ \\
    360 24v & none & 22.10 & 22.25 & 20.32 & 21.72 & $1.78\to0.53$ \\
    360 48v$^\ast$ & none & 25.12 & 25.10 & 22.06 & 24.13 & $3.07\to0.97$ \\
    DTU 3v & none & 19.59 & 19.82 & 20.22 & 20.49 & $-0.63\to-0.67$ \\
    DTU 6v & none & 21.93 & 22.04 & 21.19 & 22.34 & $0.74\to-0.30$ \\
    DTU 9v & none & 25.49 & 25.76 & 23.65 & 26.08 & $1.84\to-0.32$ \\
    \bottomrule
  \end{tabular}}
  \caption{\textbf{Training poses fixed \vs refined during optimisation} (PSNR, test poses refined; three seeds, $^\ast$seed 0). Gap: reference minus VGGT poses, fixed $\to$ refined. LLFF and Mip-NeRF 360 fixed pose values come from the same session as the refined ones and reproduce \cref{tab:controls} within $0.13$\dB.}
  \label{tab:poseopt}
\end{table}

Refining the training cameras jointly with the Gaussians, for both pose sources (\cref{tab:poseopt}), shrinks the cost of honest poses by about two thirds on Mip-NeRF 360 ($0.87\to0.29$, $1.78\to0.53$ and $3.07\to0.97$\dB at 12, 24 and 48 views), while VGGT's rotation error drops only from $0.77°$ to $0.69°$ at 12 views, $0.64°$ to $0.56°$ at 24 and $0.62°$ to $0.51°$ at 48: the cameras become consistent with the reconstruction, not with COLMAP.
On LLFF at 3 views both pose sources gain the same $0.32$ to $0.40$\dB, so there it is a general improvement rather than a fix for pose errors.
On DTU (three seeds) it gains $0.27$, $1.15$ and $2.43$\dB for VGGT poses but only $0.11$ to $0.27$\dB for the calibrated reference poses, so with both refined VGGT poses lead in PSNR at every view count and in every seed ($20.49$ \vs $19.82$, $22.34$ \vs $22.04$, $26.08$ \vs $25.76$), but only after test pose refinement; without it the reference poses are ahead by $0.5$ to $2.6$\dB.
They do not lead in geometry in any seed: Chamfer is $3.68$ \vs $3.48$, $3.50$ \vs $3.20$ and $3.48$ \vs $3.14$\,mm, and training pose refinement makes Chamfer worse at 6 and 9 views for both pose sources (\eg $2.88\to3.14$\,mm for reference poses at 9 views), another case where image metrics and geometry disagree.

With the monocular prior the gaps shrink in the same way ($-0.14\to-0.10$ at 3 LLFF views, $0.89\to0.29$ at 12 Mip-NeRF 360 views).
Misregistered test cameras explain only about $0.1$\dB of the cost: tuning the test focal length with the pose closes $1.78\to1.67$\dB at 24 views (\cref{sec:misreg}).

\begin{table*}[t]
  \centering
  \small
  \setlength{\tabcolsep}{4pt}
  \resizebox{\textwidth}{!}{\begin{tabular}{@{}l ccc cc ccc@{}}
    \toprule
    & \multicolumn{3}{c}{LLFF} & \multicolumn{2}{c}{Mip-NeRF 360} & \multicolumn{3}{c}{DTU (masked)} \\
    \cmidrule(lr){2-4}\cmidrule(lr){5-6}\cmidrule(l){7-9}
    Method (poses) & 3v & 6v & 9v & 12v & 24v & 3v & 6v & 9v \\
    \midrule
    \emph{Honest} \\
    \quad Honest recipe: VGGT poses + init, training pose refinement, VGGT depth $\lambda=0.8$ & \textbf{18.43}$^\dagger$ & \textbf{21.77} & \textbf{22.81} & \textbf{18.36} & \textbf{21.91} & \textbf{22.94} & 23.69 & \textbf{26.24} \\
    \quad VGGT poses + init, no prior & 17.17 & 20.04 & 21.61 & 17.42 & 20.33 & 20.22 & 21.19 & 23.65 \\
    \quad VGGT poses + init, mono prior ($\lambda=0.05$) & 17.85 & 20.55 & 21.92 & 17.66 & 20.50 & 22.70 & \textbf{24.50} & 25.69 \\
    \quad InstantSplat~\cite{fan2024instantsplat} (MASt3R, 1k iterations, default) & 18.30 & n/a & n/a & 17.46 & 18.42 & n/a & n/a & n/a \\
    \quad InstantSplat (10k iterations) & 17.59 & n/a & n/a & 16.06 & 15.71 & n/a & n/a & n/a \\
    \quad AnySplat~\cite{jiang2025anysplat} (feedforward, white background) & 16.59 & 17.40 & 17.38 & 13.33 & 15.40 & 19.71 & 19.91 & 20.34 \\
    \midrule
    \emph{Leaky} (reference poses) \\
    \quad VGGT init, no prior & 16.82 & 20.56 & 22.51 & 18.29 & 22.16 & 19.59 & 21.93 & 25.49 \\
    \quad SfM init, no prior & 15.89 & 20.19 & 22.13 & 18.07 & 22.53 & n/a & n/a & n/a \\
    \bottomrule
  \end{tabular}}
  \caption{\textbf{Honest baselines} (PSNR in dB, test poses refined, all scored by our evaluator). LLFF and Mip-NeRF 360 rows without the recipe come from the main grid (three seeds), except the leaky VGGT init row, which is retrained in the same session as the recipe and agrees with the main grid within $0.11$\dB. Seed 0 for DTU, AnySplat, InstantSplat and the recipe, except the DTU no prior and mono rows and the recipe at LLFF 3v and 360 12v (three seeds). $^\dagger$\,The depth weight $\lambda$ was chosen on LLFF 3v test scores, so that setting is not held out. Bold: best honest result per column.}
  \label{tab:baselines}
\end{table*}

\subsection{Honest baselines}
\label{sec:baselines}

For future honest protocol work to beat, we fixed one recipe before running it: VGGT poses and initial points, training pose refinement, test pose refinement, and unweighted VGGT depth at $\lambda=0.8$ (\cref{tab:baselines}).
It is the best honest 3DGS setting in 6 of the 7 settings not used to choose $\lambda$, losing DTU 6v to the monocular prior.
It matches or beats the usual leaky protocol in 7 of 8 settings and loses at 24 Mip-NeRF 360 views ($21.91$ \vs $22.16$); this comparison is not matched, since the leaky row has no prior and no training pose refinement.
InstantSplat at its default 1{,}000 iterations is close to the recipe at 3 LLFF views ($18.30$ \vs $18.43$), level with our plain honest runs at 12 Mip-NeRF 360 views, and behind at 24.
At 10{,}000 iterations, which we predicted would gain about 1\dB at 24 views, it is worse everywhere ($-0.71$, $-1.40$, $-2.71$\dB) for untested reasons (possibly overfitting), so we keep the default.

\emph{AnySplat}, a feedforward model, is below the honest per scene pipeline in every setting, refined or not, so it gives no evidence that the protocol changes rankings for feedforward models, which we had predicted (details in \cref{sec:anysplat}). Published leaky protocol results are in \cref{tab:published}.

\section{Discussion and limitations}
\label{sec:discussion}

\paragraph{Recommendations for reporting.}
Our results suggest six practices for few view evaluation:
\begin{enumerate*}[label=(\arabic*)]
  \item state where the poses come from and whether they used test images;
  \item report more than one view count, since conclusions at three views do not transfer;
  \item when comparing pose sources, match the initial point cloud, or report its effect separately;
  \item apply test pose refinement to every method or to none, report scores before and after it, and score the refined pose on a held out part of the test image;
  \item report pose error in pixels (\eg epipolar distance) as well as in degrees;
  \item where ground truth geometry exists, report it next to image metrics, since the two can disagree.
\end{enumerate*}
Our code computes all of these, and the honest recipe of \cref{sec:baselines} is a baseline for honest protocol methods to beat.

\paragraph{Limitations.}
\begin{enumerate*}[label=(\roman*)]
  \item \emph{COLMAP is the reference} for pose errors and test cameras, and is not exact at the $0.1°$ level, so we measure the cost under the standard evaluation geometry; with DTU's calibration as reference the trend is the same, so VGGT's cost is not an artefact of a COLMAP reference. Training only COLMAP, however, may be favoured by sharing the reference's biases, and we did not run it on DTU.
  \item \emph{Why VGGT's errors are cheap is only partly explained}: two explanations are rejected, and VGGT's cost stays below what its image space error predicts (\cref{sec:why}).
  \item \emph{Seeds}: the 48 view, MASt3R, DA3, FSGS, AnySplat, InstantSplat, and perturbation results use one seed (three seed spread $\le0.11$\dB; DTU $\le0.44$\dB and $\le0.07$\,mm).
  \iftrainonlycolmap\item \emph{Training only COLMAP} is one seed on the scenes it registers (1 or 2 of 7 on Mip-NeRF 360).\else\item \emph{Training only COLMAP}: we report how often it registers all views (\cref{sec:cost}) but not the reconstruction cost of its poses.\fi
  \item \emph{Geometry on DTU only}, and relative (floaters).
  \item \emph{The recipe} was tuned on one setting.
  \item \emph{Scope}: 3DGS and FSGS at 10k iterations, one feedforward model; no training pose refinement at 6/9 LLFF views.
\end{enumerate*}

\section{Conclusion}
\label{sec:conclusion}

Measured honestly, the price of feedforward honest poses in few view Gaussian splatting is close to zero at three views and grows to about 2\dB at 9 views of a DTU object and 3\dB at 48 views of a 360° scene, in images and in geometry, although the estimated poses do not get worse. SfM on the training views avoids most of this cost where it works, but on 360° scenes it rarely registers every view.
Looking forward, an honest estimator with the coverage of feedforward models and the accuracy of SfM would remove most of this cost.
Several rarely stated evaluation choices change the conclusions.

{
    \small
    \bibliographystyle{ieeenat_fullname}
    \bibliography{main}
}

\clearpage
\appendix
\section*{Appendix}

All numbers below are copied from the aggregated result tables in the repository (\texttt{docs/results/}); means are over scenes within a seed, then mean $\pm$ standard deviation over three seeds.

\section{Pose leakage controls with and without test pose refinement}

\begin{table}[H]
  \centering
  \small
  \begin{tabular}{@{}l ccc@{}}
    \toprule
    Setting & \makecell{COLMAP\\SfM init} & \makecell{COLMAP\\VGGT init} & \makecell{VGGT\\poses} \\
    \midrule
    LLFF 3v & 15.89 / 15.79 & 16.80 / 16.67 & 17.17 / 16.07 \\
    LLFF 6v & 20.19 / 20.12 & 20.67 / 20.55 & 20.04 / 18.22 \\
    LLFF 9v & 22.13 / 21.99 & 22.54 / 22.39 & 21.61 / 19.46 \\
    360 12v & 18.07 / 18.03 & 18.30 / 18.23 & 17.42 / 15.96 \\
    360 24v & 22.53 / 22.48 & 22.15 / 22.08 & 20.33 / 17.36 \\
    \bottomrule
  \end{tabular}
  \caption{PSNR with test poses refined / not refined, no depth prior.}
  \label{tab:controls_full}
\end{table}

\section{VGGT pose error per scene}

\begin{table}[H]
  \centering
  \footnotesize
  \setlength{\tabcolsep}{2.2pt}
  \begin{tabular}{@{}l cccccccc@{}}
    \toprule
    LLFF & fern & flower & fortress & horns & leaves & orchids & room & trex \\
    \midrule
    3v & 0.09 & 0.17 & 0.18 & 0.18 & 0.33 & 0.33 & 0.04 & 0.26 \\
    6v & 0.14 & 0.18 & 0.20 & 0.20 & 0.20 & 0.84 & 0.04 & 0.18 \\
    9v & 0.08 & 0.15 & 0.25 & 0.22 & 0.24 & 0.64 & 0.06 & 0.22 \\
    \midrule
    360 & bicycle & bonsai & counter & garden & kitchen & room & stump & \\
    \midrule
    12v & 0.63 & 0.64 & 0.85 & 0.30 & 0.62 & 0.92 & 1.44 & \\
    24v & 0.40 & 0.78 & 0.73 & 0.31 & 0.63 & 0.85 & 0.82 & \\
    \midrule
    \multicolumn{9}{@{}l}{Depth Anything 3} \\
    LLFF 3v & 0.04 & 0.46 & 0.14 & 0.21 & 0.21 & 0.69 & 0.04 & 0.19 \\
    LLFF 9v & 0.08 & 0.27 & 0.19 & 0.18 & 0.23 & 0.77 & 0.05 & 0.15 \\
    360 12v & 0.34 & 0.52 & 0.45 & 0.29 & 0.32 & 0.41 & 1.43 & \\
    360 24v & 0.42 & 0.37 & 0.29 & 0.26 & 0.31 & 0.32 & 0.99 & \\
    \bottomrule
  \end{tabular}
  \caption{Rotation error (degrees) of the honest training cameras (VGGT; bottom: Depth Anything 3, scene order as above) against full view COLMAP after similarity alignment. Relative camera centre errors are 0.008 to 0.072 (LLFF) and 0.008 to 0.041 (Mip-NeRF 360).}
  \label{tab:pose_err}
\end{table}

\section{Full results tables}
\Cref{tab:full} lists every cell of the grid with SSIM and LPIPS.

\begin{table*}[t]
  \centering
  \footnotesize
  \begin{tabular}{@{}ll l ccc@{}}
    \toprule
    Setting & Poses (init) & Prior & PSNR$\uparrow$ & SSIM$\uparrow$ & LPIPS$\downarrow$ \\
    \midrule
    \multirow{11}{*}{LLFF 3v}
      & COLMAP (SfM) & none & $15.89\pm0.10$ & $0.480\pm0.003$ & $0.410\pm0.003$ \\
      & COLMAP (SfM) & mono & $17.20\pm0.07$ & $0.543\pm0.005$ & $0.364\pm0.005$ \\
      & COLMAP (SfM) & VGGT, conf. & $16.50\pm0.10$ & $0.517\pm0.008$ & $0.383\pm0.007$ \\
      & COLMAP (VGGT) & none & $16.80\pm0.06$ & $0.539\pm0.001$ & $0.345\pm0.001$ \\
      & COLMAP (VGGT) & mono & $17.77\pm0.01$ & $0.566\pm0.001$ & $0.324\pm0.001$ \\
      & COLMAP (VGGT) & VGGT & $17.53\pm0.06$ & $0.554\pm0.001$ & $0.334\pm0.003$ \\
      & COLMAP (VGGT) & VGGT, conf. & $17.25\pm0.08$ & $0.556\pm0.002$ & $0.333\pm0.002$ \\
      & VGGT & none & $17.17\pm0.05$ & $0.578\pm0.001$ & $0.318\pm0.001$ \\
      & VGGT & mono & $\mathbf{17.85\pm0.04}$ & $0.596\pm0.001$ & $0.304\pm0.001$ \\
      & VGGT & VGGT & $17.71\pm0.04$ & $\mathbf{0.604\pm0.001}$ & $\mathbf{0.298\pm0.001}$ \\
      & VGGT & VGGT, conf. & $17.37\pm0.04$ & $0.589\pm0.001$ & $0.309\pm0.001$ \\
    \midrule
    \multirow{11}{*}{LLFF 6v}
      & COLMAP (SfM) & none & $20.19\pm0.19$ & $0.684\pm0.004$ & $0.263\pm0.005$ \\
      & COLMAP (SfM) & mono & $\mathbf{21.45\pm0.08}$ & $\mathbf{0.729\pm0.001}$ & $\mathbf{0.226\pm0.001}$ \\
      & COLMAP (SfM) & VGGT, conf. & $20.58\pm0.01$ & $0.700\pm0.002$ & $0.249\pm0.001$ \\
      & COLMAP (VGGT) & none & $20.67\pm0.04$ & $0.692\pm0.001$ & $0.241\pm0.001$ \\
      & COLMAP (VGGT) & mono & $21.37\pm0.04$ & $0.706\pm0.000$ & $0.231\pm0.000$ \\
      & COLMAP (VGGT) & VGGT & $20.98\pm0.06$ & $0.698\pm0.001$ & $0.238\pm0.002$ \\
      & COLMAP (VGGT) & VGGT, conf. & $20.88\pm0.06$ & $0.700\pm0.001$ & $0.236\pm0.001$ \\
      & VGGT & none & $20.04\pm0.07$ & $0.675\pm0.001$ & $0.261\pm0.001$ \\
      & VGGT & mono & $20.55\pm0.04$ & $0.684\pm0.001$ & $0.253\pm0.001$ \\
      & VGGT & VGGT & $20.47\pm0.03$ & $0.686\pm0.004$ & $0.249\pm0.000$ \\
      & VGGT & VGGT, conf. & $20.16\pm0.03$ & $0.679\pm0.000$ & $0.257\pm0.001$ \\
    \midrule
    \multirow{11}{*}{LLFF 9v}
      & COLMAP (SfM) & none & $22.13\pm0.22$ & $0.768\pm0.006$ & $0.211\pm0.005$ \\
      & COLMAP (SfM) & mono & $\mathbf{23.02\pm0.05}$ & $\mathbf{0.794\pm0.001}$ & $\mathbf{0.185\pm0.002}$ \\
      & COLMAP (SfM) & VGGT, conf. & $22.25\pm0.08$ & $0.770\pm0.003$ & $0.206\pm0.002$ \\
      & COLMAP (VGGT) & none & $22.54\pm0.07$ & $0.752\pm0.000$ & $0.202\pm0.001$ \\
      & COLMAP (VGGT) & mono & $22.86\pm0.01$ & $0.760\pm0.000$ & $0.194\pm0.000$ \\
      & COLMAP (VGGT) & VGGT & $22.68\pm0.04$ & $0.755\pm0.000$ & $0.198\pm0.000$ \\
      & COLMAP (VGGT) & VGGT, conf. & $22.63\pm0.02$ & $0.755\pm0.000$ & $0.199\pm0.000$ \\
      & VGGT & none & $21.61\pm0.07$ & $0.721\pm0.001$ & $0.231\pm0.002$ \\
      & VGGT & mono & $21.92\pm0.02$ & $0.730\pm0.001$ & $0.222\pm0.000$ \\
      & VGGT & VGGT & $21.78\pm0.01$ & $0.730\pm0.000$ & $0.222\pm0.000$ \\
      & VGGT & VGGT, conf. & $21.69\pm0.03$ & $0.724\pm0.001$ & $0.227\pm0.001$ \\
    \midrule
    \multirow{11}{*}{360 12v}
      & COLMAP (SfM) & none & $18.07\pm0.04$ & $0.510\pm0.001$ & $0.399\pm0.002$ \\
      & COLMAP (SfM) & mono & $18.44\pm0.10$ & $\mathbf{0.525\pm0.001}$ & $0.387\pm0.001$ \\
      & COLMAP (SfM) & VGGT, conf. & $18.29\pm0.04$ & $0.523\pm0.001$ & $0.390\pm0.001$ \\
      & COLMAP (VGGT) & none & $18.30\pm0.04$ & $0.509\pm0.001$ & $0.382\pm0.001$ \\
      & COLMAP (VGGT) & mono & $\mathbf{18.53\pm0.04}$ & $0.518\pm0.001$ & $\mathbf{0.375\pm0.001}$ \\
      & COLMAP (VGGT) & VGGT & $18.44\pm0.02$ & $0.515\pm0.001$ & $0.380\pm0.001$ \\
      & COLMAP (VGGT) & VGGT, conf. & $18.32\pm0.01$ & $0.515\pm0.000$ & $0.377\pm0.001$ \\
      & VGGT & none & $17.42\pm0.01$ & $0.428\pm0.001$ & $0.424\pm0.000$ \\
      & VGGT & mono & $17.66\pm0.02$ & $0.436\pm0.000$ & $0.417\pm0.001$ \\
      & VGGT & VGGT & $17.51\pm0.03$ & $0.436\pm0.001$ & $0.415\pm0.001$ \\
      & VGGT & VGGT, conf. & $17.45\pm0.03$ & $0.434\pm0.001$ & $0.417\pm0.001$ \\
    \midrule
    \multirow{11}{*}{360 24v}
      & COLMAP (SfM) & none & $22.53\pm0.04$ & $0.718\pm0.001$ & $0.253\pm0.001$ \\
      & COLMAP (SfM) & mono & $\mathbf{22.97\pm0.03}$ & $\mathbf{0.728\pm0.000}$ & $\mathbf{0.244\pm0.000}$ \\
      & COLMAP (SfM) & VGGT, conf. & $22.82\pm0.07$ & $0.727\pm0.002$ & $0.246\pm0.001$ \\
      & COLMAP (VGGT) & none & $22.15\pm0.08$ & $0.704\pm0.002$ & $0.250\pm0.001$ \\
      & COLMAP (VGGT) & mono & $22.26\pm0.04$ & $0.708\pm0.000$ & $0.247\pm0.000$ \\
      & COLMAP (VGGT) & VGGT & $22.16\pm0.03$ & $0.705\pm0.000$ & $0.249\pm0.001$ \\
      & COLMAP (VGGT) & VGGT, conf. & $22.10\pm0.03$ & $0.705\pm0.000$ & $0.249\pm0.001$ \\
      & VGGT & none & $20.33\pm0.05$ & $0.567\pm0.001$ & $0.324\pm0.001$ \\
      & VGGT & mono & $20.50\pm0.04$ & $0.572\pm0.001$ & $0.321\pm0.001$ \\
      & VGGT & VGGT & $20.46\pm0.02$ & $0.573\pm0.001$ & $0.318\pm0.000$ \\
      & VGGT & VGGT, conf. & $20.35\pm0.04$ & $0.570\pm0.001$ & $0.322\pm0.001$ \\
    \bottomrule
  \end{tabular}
  \caption{\textbf{All cells}, test poses refined, $\lambda=0.05$. ``COLMAP (VGGT)'': COLMAP poses with the VGGT point cloud as initialisation. }
  \label{tab:full}
\end{table*}

\section{Training pose refinement at 24 views, per scene}

\begin{table}[H]
  \centering
  \small
  \setlength{\tabcolsep}{3.5pt}
  \begin{tabular}{@{}l cccc cc@{}}
    \toprule
    & \multicolumn{2}{c}{COLMAP, VGGT init} & \multicolumn{2}{c}{VGGT poses} & \multicolumn{2}{c}{Gap} \\
    \cmidrule(lr){2-3}\cmidrule(lr){4-5}\cmidrule(l){6-7}
    Scene & fixed & refined & fixed & refined & fixed & refined \\
    \midrule
    bicycle & 20.90 & 21.32 & 18.72 & 20.71 & 2.18 & 0.61 \\
    bonsai  & 19.99 & 20.29 & 19.56 & 21.07 & 0.43 & $-0.78$ \\
    counter & 22.42 & 22.55 & 20.94 & 22.31 & 1.48 & 0.23 \\
    garden  & 23.23 & 23.45 & 21.45 & 22.82 & 1.78 & 0.63 \\
    kitchen & 21.63 & 21.29 & 19.62 & 20.33 & 2.01 & 0.95 \\
    room    & 24.23 & 24.25 & 22.05 & 23.29 & 2.18 & 0.96 \\
    stump   & 22.33 & 22.62 & 19.85 & 21.47 & 2.47 & 1.16 \\
    \bottomrule
  \end{tabular}
  \caption{Mip-NeRF 360, 24 views, no prior, PSNR with test poses refined, mean of three seeds.}
  \label{tab:poseopt_scene}
\end{table}

\section{Rescoring with longer and focal aware test pose refinement}

\begin{table}[H]
  \centering
  \small
  \setlength{\tabcolsep}{3pt}
  \begin{tabular}{@{}l ccc@{}}
    \toprule
    Run (3 seeds $\times$ 7 scenes) & none & 200 steps & 600 steps \\
    \midrule
    COLMAP, VGGT init & 22.05 & 22.10 & 22.10 \\
    \quad + training poses refined & 21.71 & 22.25 & 22.26 \\
    VGGT poses & 17.34 & 20.32 & 20.32 \\
    \quad + training poses refined & 18.07 & 21.72 & 21.73 \\
    \bottomrule
  \end{tabular}
  \caption{Mip-NeRF 360, 24 views: PSNR with no, standard and 3$\times$ longer test pose refinement.}
  \label{tab:reeval_full}
\end{table}

\begin{table}[H]
  \centering
  \footnotesize
  \setlength{\tabcolsep}{3pt}
  \resizebox{\linewidth}{!}{\begin{tabular}{@{}l c cc@{}}
    \toprule
    & VGGT focal & \multicolumn{2}{c}{PSNR standard $\to$ pose + focal (focal scale)} \\
    \cmidrule(l){3-4}
    Scene & error & training poses fixed & training poses refined \\
    \midrule
    bicycle & 1.2\% & 18.75 $\to$ 18.77 (1.0014) & 20.67 $\to$ 20.71 (1.0004) \\
    bonsai  & 6.2\% & 19.60 $\to$ 19.68 (1.0052) & 21.17 $\to$ 21.27 (1.0039) \\
    counter & 0.2\% & 20.91 $\to$ 20.98 (1.0006) & 22.30 $\to$ 22.42 (1.0007) \\
    garden  & 1.6\% & 21.46 $\to$ 21.52 (1.0008) & 22.77 $\to$ 22.91 (1.0006) \\
    kitchen & 1.9\% & 19.42 $\to$ 19.70 (1.0031) & 20.18 $\to$ 20.33 (1.0014) \\
    room    & 2.6\% & 22.06 $\to$ 22.32 (1.0022) & 23.38 $\to$ 23.79 (1.0024) \\
    stump   & 1.9\% & 19.83 $\to$ 19.89 (1.0048) & 21.49 $\to$ 21.61 (1.0034) \\
    \bottomrule
  \end{tabular}}
  \caption{Focal aware rescoring, VGGT poses, Mip-NeRF 360 24 views, seed 0 (300 steps). Seed 0 means: COLMAP with VGGT init $22.07\to22.08$ (fixed) and $22.23\to22.26$ (refined); VGGT poses $20.29\to20.41$ and $21.71\to21.86$.}
  \label{tab:focal}
\end{table}

\section{Published COLMAP protocol results}
\begin{table}[t]
  \centering
  \small
  \resizebox{\linewidth}{!}{\begin{tabular}{@{}l c c l@{}}
    \toprule
    Method (as reported) & LLFF 3v & 360 24v & Initialisation \\
    \midrule
    3DGS (run by DNGaussian~\cite{li2024dngaussian}) & 15.52 & n/a & random \\
    DNGaussian~\cite{li2024dngaussian} & 19.12 & n/a & random \\
    3DGS (run by FSGS~\cite{zhu2024fsgs}) & 17.43 & 20.89 & SfM, training views \\
    FSGS~\cite{zhu2024fsgs} & 20.31 & 23.70 & SfM + stereo \\
    3DGS (run by CoR-GS~\cite{zhang2024corgs}) & 19.22 & n/a & FSGS's stereo cloud \\
    CoR-GS~\cite{zhang2024corgs} & 20.45 & n/a & same \\
    \midrule
    Ours, 3DGS, COLMAP poses, SfM init, not refined & 15.79 & 22.48 & SfM, training views \\
    \bottomrule
  \end{tabular}}
  \caption{\textbf{Published COLMAP protocol results} on the same LLFF split (PSNR, copied from the papers). All use full view COLMAP poses and no test pose refinement, so they compare with our leaky, unrefined row, not with honest pose results. Mip-NeRF 360 values are FSGS's 24 view, 1/8 resolution numbers; CoR-GS reports Mip-NeRF 360 at 1/4 resolution, which is not comparable.}
  \label{tab:published}
\end{table}

\section{Additional results}

\subsection{Depth priors}
\label{sec:priors}

Depth priors give small gains that shrink with the number of views (\cref{tab:priors}): under VGGT poses the monocular prior adds $0.67$\dB at 3 LLFF views and $0.17$\dB at 24 Mip-NeRF 360 views.
At the shared default weight $\lambda=0.05$ the monocular prior has the best PSNR everywhere; with the weight tuned (at 3 LLFF and 12 Mip-NeRF 360 views, \cref{tab:lambda}) the two are tied in PSNR ($18.18$ \vs $18.11$; $17.85$ \vs $17.78$) and VGGT depth is better in SSIM and LPIPS.
On DTU the monocular prior's large PSNR gains come with worse geometry (\cref{sec:flips}).
Per scene, priors almost never hurt under honest poses with the dense VGGT start, whereas under the usual COLMAP poses with sparse SfM points their largest gains and their only sizeable losses come from repairing or disturbing the sparse start (\cref{fig:scene_map}).

Weighting VGGT depth by VGGT's own confidence is below uniform weighting in every setting, because VGGT is most confident where other training views already constrain the scene; a test with inverted and shuffled weights supports this (\cref{sec:conf}).

\subsection{Why VGGT's errors are cheap: tests}
\label{sec:why_tests}
\emph{Agreement between cameras explains the focal part only.}
A 2\% focal error shared by all cameras costs almost nothing ($0.10$ to $0.15$\dB on LLFF, against $1.68$ to $4.09$\dB when independent per camera).
For rotation, correlated errors are no cheaper on LLFF ($2.62$ \vs $2.18$\dB at 6 views) and only 25 to 30\% cheaper on Mip-NeRF 360, and VGGT's errors relative to neighbouring cameras ($0.20°$ to $0.71°$ in rotation, $2.6°$ to $5.0°$ in translation direction) are as large as random errors that cost 1 to 3\dB.
So intercamera consistency does not explain why VGGT's rotation and translation errors are cheap.

\emph{Consistency between poses and geometry.} A remaining candidate is that VGGT's cameras and its point cloud come from one network and agree with each other, whereas the perturbation experiments move the cameras away from an initial cloud that stays aligned with the exact poses.
We test this by unprojecting the initial cloud through the perturbed cameras, and in reverse by giving VGGT's poses a cloud that agrees with the exact cameras; predictions and rejection criteria were fixed before the runs.
The main test rejects it: with the initial cloud unprojected through the perturbed cameras the cost is unchanged ($3.41\to3.32$\dB for a $0.3°$ rotation error and $3.19\to3.09$\dB for 3\% translation at 9 LLFF views; $2.63\to2.66$ and $4.87\to5.01$\dB at 24 Mip-NeRF 360 views; each paired with its own control, whose two clouds differ by at most $0.12$\dB), far above the half we had required.
In the reverse case, VGGT's poses with a cloud that agrees with the exact cameras lose only $0.22$ and $0.18$\dB, between our thresholds for support and rejection.
So two explanations are tested and rejected: agreement between cameras (except for a shared focal error) and agreement between poses and initial geometry.
\emph{Image space error (exploratory, post hoc).}
After these results we tested one more predictor, with its criterion written down before any number was computed: the symmetric epipolar distance, in pixels, of COLMAP's feature tracks under the estimated cameras, which lets rotation, translation and focal errors cancel.
Over the perturbed camera sets and VGGT's cameras, it ranks the PSNR cost far better than rotation in degrees (Spearman $\rho=0.63$ to $0.83$ \vs $0.05$ to $0.58$), best of the candidates in all five settings.
On LLFF, VGGT's errors are small in the image ($0.6$\,px against $1.5$\,px for a random $0.3°$ rotation), so its rotation, translation and focal errors partly cancel.
The criterion is met only in part: a fit on the perturbed sets still overestimates VGGT's cost in every setting ($1.61$ predicted \vs $0.87$\dB at 9 LLFF views), halves the error of the degree fit only at 24 Mip-NeRF 360 views, and on Mip-NeRF 360 VGGT's image space error is as large as the random noise's although it costs less.
So VGGT's low cost is only partly explained; what the experiments do show is that pose error in degrees is a poor predictor of reconstruction quality, and image space error a much better one.

\subsection{Depth loss weight}
\label{sec:lambda}
\begin{table}[H]
  \centering
  \small
  \resizebox{\linewidth}{!}{\begin{tabular}{@{}l ccc ccc@{}}
    \toprule
    & \multicolumn{3}{c}{Monocular (DA-V2)} & \multicolumn{3}{c}{VGGT depth} \\
    \cmidrule(lr){2-4}\cmidrule(l){5-7}
    $\lambda$ & PSNR & SSIM & LPIPS & PSNR & SSIM & LPIPS \\
    \midrule
    0.0125 & 17.64 & 0.591 & 0.307 & 17.44 & 0.590 & 0.307 \\
    0.05$^\dagger$ & 17.91 & 0.598 & 0.303 & 17.73 & 0.603 & 0.297 \\
    0.2 & 18.02 & 0.597 & 0.304 & 17.97 & 0.617 & 0.289 \\
    0.8 & \textbf{18.18} & 0.594 & 0.309 & 18.11 & \textbf{0.625} & \textbf{0.287} \\
    3.2 & 18.04 & 0.576 & 0.324 & 18.04 & 0.620 & 0.295 \\
    \midrule
    \multicolumn{7}{@{}l}{\emph{Mip-NeRF 360, 12 views, seed 0}} \\
    0.05 & 17.66 & 0.438 & 0.416 & 17.55 & 0.437 & 0.414 \\
    0.2 & 17.77 & 0.440 & 0.416 & 17.69 & 0.444 & 0.408 \\
    0.8 & \textbf{17.85} & 0.442 & 0.419 & 17.75 & 0.452 & \textbf{0.404} \\
    3.2 & 17.76 & 0.434 & 0.432 & 17.78 & \textbf{0.455} & 0.406 \\
    \bottomrule
  \end{tabular}}
  \caption{\textbf{Depth loss weight sweep}, VGGT poses and init. Top: LLFF 3 views, three seeds (seed std of the scene mean $0.01$ to $0.04$\dB). $^\dagger$Seed 0 reproduction of the default used in all other tables; the three seed values there are $17.85$ and $17.71$. Without a prior: $17.17$.}
  \label{tab:lambda}
\end{table}
The two priors use different losses (a bounded Pearson loss for monocular disparity, a normalised $\mathcal{L}_1$ for VGGT depth), so one shared weight can favour either.
\Cref{tab:lambda} sweeps $\lambda$ over a factor of 256 at 3 LLFF views under VGGT poses, the honest setting where priors matter most.
Both priors peak at $\lambda=0.8$ in PSNR, about $0.3$\dB above the default, so every other prior result in this paper is a conservative estimate of what a tuned prior gives (here about $+1$\dB over no prior).
At their best weights the two priors are tied in PSNR ($18.18$ \vs $18.11$, about two seed standard deviations apart, with the monocular prior ahead on only 10 of 24 scene seed pairs); the monocular prior's clear lead exists only at small $\lambda$ ($0.20$\dB and 21 of 24 wins at $0.0125$).
VGGT depth is better in SSIM and LPIPS at every $\lambda\ge0.05$, and the gap widens with $\lambda$: the monocular prior's SSIM falls from $0.598$ to $0.576$ between $0.05$ and $3.2$ while VGGT depth stays near $0.62$, which suggests that a strong monocular prior blurs structure the multiview prior preserves.
The fair statement is therefore that, at 3 LLFF views with VGGT poses, the two priors are tied in PSNR at their best weights and the multiview prior is better perceptually. A second sweep at 12 Mip-NeRF 360 views (seed 0, bottom of \cref{tab:lambda}) gives the same picture: the best PSNRs are tied ($17.85$ for the monocular prior at $\lambda=0.8$ \vs $17.78$ for VGGT depth at $3.2$, within the $0.3$\dB bar we set beforehand) and VGGT depth is better in SSIM and LPIPS at every $\lambda\ge0.2$; unlike on LLFF, VGGT depth does not peak at $0.8$ but stays flat up to $3.2$. The gains and rankings at the other settings in \cref{tab:priors} use $\lambda=0.05$.

\subsection{Depth priors with matched initialisation}
\label{sec:priors_table}
\begin{table}[H]
  \centering
  \small
  \setlength{\tabcolsep}{3.5pt}
  \resizebox{\linewidth}{!}{\begin{tabular}{@{}l c ccc ccc@{}}
    \toprule
    & & \multicolumn{3}{c}{VGGT poses: $\Delta$PSNR} & \multicolumn{3}{c}{Ref.\ poses, VGGT init: $\Delta$} \\
    \cmidrule(lr){3-5}\cmidrule(l){6-8}
    Setting & none & mono & VGGT & conf. & mono & VGGT & conf. \\
    \midrule
    LLFF 3v & 17.17 & \textbf{+0.67} & +0.54 & +0.19 & \textbf{+0.96} & +0.73 & +0.45 \\
    LLFF 6v & 20.04 & \textbf{+0.51} & +0.43 & +0.12 & \textbf{+0.70} & +0.32 & +0.21 \\
    LLFF 9v & 21.61 & \textbf{+0.31} & +0.17 & +0.08 & \textbf{+0.33} & +0.14 & +0.09 \\
    360 12v & 17.42 & \textbf{+0.24} & +0.09 & +0.03 & \textbf{+0.23} & +0.14 & +0.02 \\
    360 24v & 20.33 & \textbf{+0.17} & +0.13 & +0.03 & \textbf{+0.11} & +0.01 & $-0.05$ \\
    \bottomrule
  \end{tabular}}
  \caption{\textbf{Depth priors with matched initialisation.} PSNR gain of each prior over the same setting without a prior (three seeds, $\lambda=0.05$). ``none'': VGGT pose PSNR without a prior. conf.: VGGT depth weighted by VGGT's confidence.}
  \label{tab:priors}
\end{table}

\subsection{Other pose estimators and a second method}
\label{sec:robust}
\begin{table}[H]
  \centering
  \small
  \setlength{\tabcolsep}{4pt}
  \resizebox{\linewidth}{!}{\begin{tabular}{@{}l cccc@{}}
    \toprule
    & \multicolumn{4}{c}{Cost of honest poses, refined (not refined)} \\
    \cmidrule(l){2-5}
    Setting & Ours, VGGT & Ours, DA3$^\ast$ & Ours, MASt3R$^\ast$ & FSGS, VGGT$^\ast$ \\
    \midrule
    LLFF 3v & $-0.37$ (0.60) & 0.04 (0.92) & $-1.04$ (0.04) & 0.64 (1.90) \\
    LLFF 9v & 0.93 (2.93) & 0.97 (2.48) & 0.17 (2.37) & 1.24 (3.69) \\
    360 12v & 0.88 (2.27) & 0.83 (1.68) & 0.48 (1.75) & 0.76 (2.22) \\
    360 24v & 1.82 (4.72) & 1.87 (3.38) & 1.71 (4.15) & 1.57 (4.76) \\
    DTU 3v  & $-0.63$ (0.62) & n/a & n/a & $-0.95$ (0.63) \\
    \bottomrule
  \end{tabular}}
  \caption{\textbf{Other honest pose estimators and a second method.} Depth Anything 3 or MASt3R replaces VGGT for the honest poses and the initial points (each control uses COLMAP poses with that model's cloud); FSGS replaces our 3DGS pipeline with the same cameras and VGGT cloud. $^\ast$Seed 0. MASt3R's training cameras are $0.31°$/$0.36°$ from COLMAP at 3/9 LLFF views and $1.35°$/$1.03°$ at 12/24 Mip-NeRF 360 views; COLMAP with the MASt3R cloud scores $0.7$ to $1.7$\dB below COLMAP with the VGGT cloud, so compare the trend across estimators, not the level.}
  \label{tab:robust}
\end{table}

\subsection{Why confidence weighting hurts}
\label{sec:conf}
Weighting VGGT depth by VGGT's own confidence is below uniform weighting in every setting.
We hypothesised that VGGT is confident where a point is seen by several views, which are already constrained by the photometric loss, so confidence weighting moves the depth supervision away from where it is needed.
The predictions fixed in advance hold.
The lowest confidence fifth of pixels is seen by no other training view 50\% (LLFF 3v) and 33\% (Mip-NeRF 360 12v) of the time, the highest fifth only 4\% and 6\%.
Inverting the weights (same mean) helps slightly ($+0.08$ and $+0.03$\dB over uniform, against $-0.31$ and $-0.12$\dB for confidence weighting), and shuffling them is neutral ($+0.02$, $-0.02$\dB), so the harm comes from where the weight falls, not from its total.
This is correlational evidence plus an intervention, not proof.

\subsection{Prior gains and per scene help/hurt map}
\label{sec:scenes}
\begin{figure}[H]
  \centering
  \includegraphics[width=\linewidth]{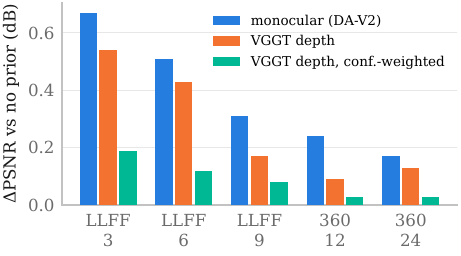}
  \caption{\textbf{Prior gains shrink with views.} $\Delta$PSNR over no prior under VGGT poses at the default $\lambda=0.05$ (left half of \cref{tab:priors}).}
  \label{fig:prior_gain}
\end{figure}
\begin{figure*}[t]
  \centering
  \includegraphics[width=\textwidth]{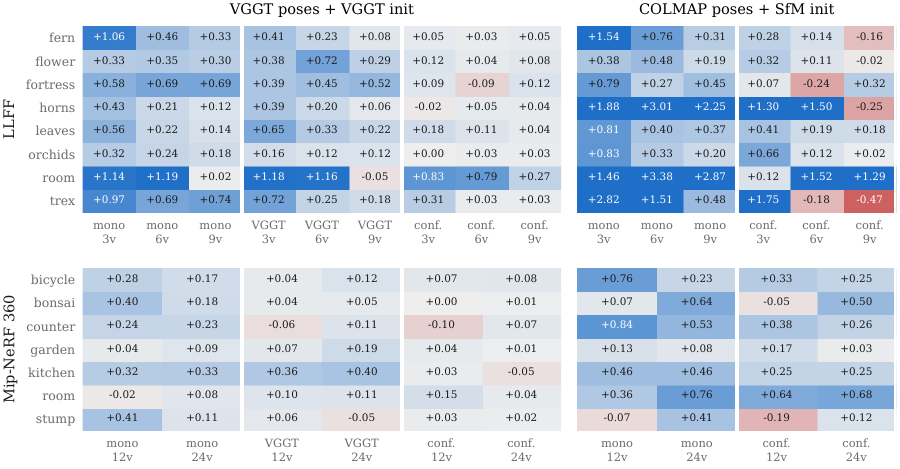}
  \caption{\textbf{Per scene help/hurt map.} $\Delta$PSNR (dB) of each depth prior over the same setting without a prior, per scene and view count, mean of three seeds. Blue: the prior helps; red: it hurts. Left: honest VGGT poses with the VGGT point cloud. Right: the usual COLMAP poses with sparse SfM initialisation (plain VGGT depth was not run there).}
  \label{fig:scene_map}
\end{figure*}
\Cref{fig:scene_map} breaks the prior gains (at $\lambda=0.05$) down per scene, which is where the aggregate ranking could hide damage.

\emph{Under honest poses with the dense VGGT start, priors almost never hurt.} Only 8 of 114 scene level gains are negative, and none is below $-0.10$\dB; the monocular prior is negative once in 38 cases ($-0.02$\dB, Mip-NeRF 360 room at 12 views).
\emph{Under the usual COLMAP poses with sparse SfM points, the picture is more extreme in both directions.} The monocular prior gains up to $3.38$\dB (LLFF room at 6 views) and $3.01$\dB (horns), scenes where the sparse start leaves large floaters, while confidence weighted VGGT depth hurts in 8 of 38 cases, down to $-0.47$\dB (trex at 9 views).
Much of what a depth prior is credited with under the standard protocol is therefore repairing a poor initialisation; with a dense start the same priors give smaller but safer gains.

\emph{The prior ranking is scene dependent, and the dependence is stable across view counts.} Plain VGGT depth beats the monocular prior in 12 of the 38 scene level comparisons under VGGT poses, and they cluster in a few scenes: LLFF leaves at all three view counts, LLFF flower at 3 and 6 views, and Mip-NeRF 360 garden, kitchen and room at both 12 and 24 views.
Confidence weighting keeps most of VGGT depth's gain only on LLFF room ($+0.83$ \vs $+1.18$\dB at 3 views, $+0.79$ \vs $+1.16$ at 6).

\emph{We cannot yet tie these patterns to scene types.} With 15 scenes, each carrying several overlapping tags (foliage, thin structures, reflective, textureless, indoor/outdoor), every tag covers between one and seven scenes, and the tags we assigned do not predict the pattern: the only textureless scene on each dataset is called ``room'', yet LLFF room has the largest monocular gains under VGGT poses ($+1.14$, $+1.19$\dB at 3 and 6 views) while Mip-NeRF 360 room has almost none ($-0.02$, $+0.08$\dB), and the seven foliage scenes span gains from $+0.04$ to $+1.06$\dB.
A scene type claim would need region level labels and more scenes.

\begin{figure*}[t]
  \centering
  \IfFileExists{figures/error_maps.pdf}{\includegraphics[width=\linewidth]{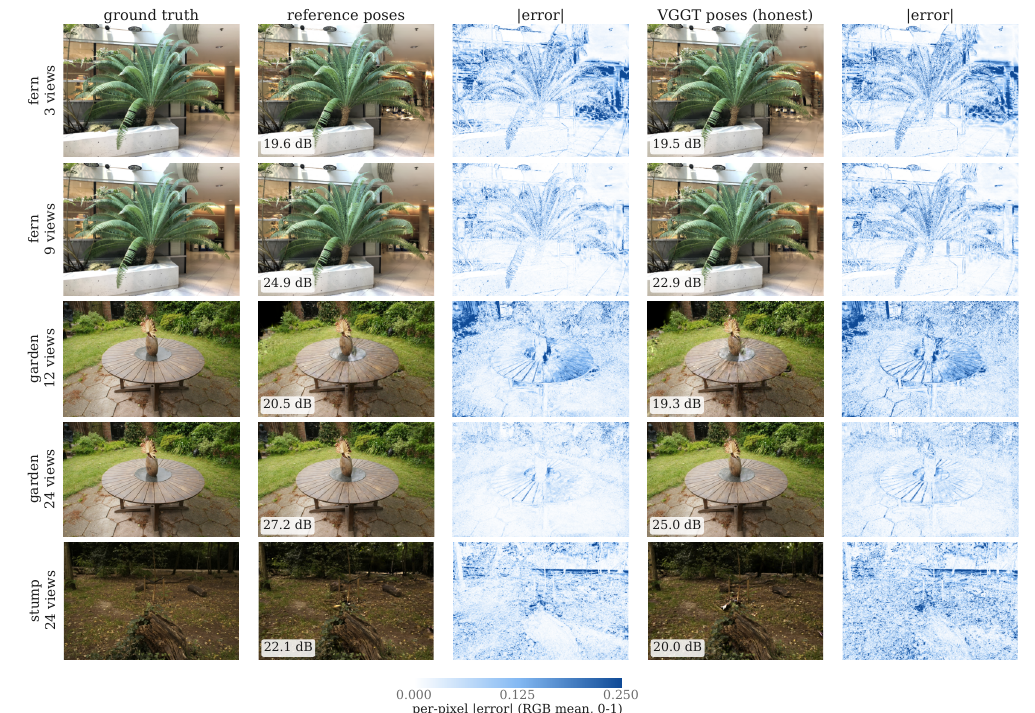}}{\fbox{\parbox[c][0.3\linewidth][c]{0.95\linewidth}{\centering\pending{: reference vs honest renders with error maps, fern 3v/9v, garden 12v/24v, stump 24v}}}}
  \caption{\textbf{Reference \vs honest renders at low and high view counts}, with per pixel absolute error on one colour scale (no prior, same VGGT initial points, test poses refined, seed 0, middle test view; PSNR of that view). Fern at 9 views is the failure case of \cref{sec:failure}.}
  \label{fig:error_maps}
\end{figure*}

\subsection{A failure case: accurate poses that still cost 2\,dB}
\label{sec:failure}
The largest honest pose cost on LLFF is on fern at 9 views ($2.19$\dB, matched init, test poses refined, seed 0), yet fern's VGGT cameras are the most accurate in the dataset by every pose measure: $0.08°$ rotation error, $1.2\%$ centre error, $0.2\%$ focal error and $0.49$\,px mean epipolar error.
No pose error threshold in degrees would flag this scene.
The cost is not specific to VGGT: random rotation noise of the same image space size ($0.10°$, $0.49$\,px) costs $1.97$\dB on the same scene, and a $1\%$ translation error ($0.50$\,px) $1.86$\dB.
On fern at 9 views, half a pixel of camera error is enough to lose about 2\dB, more than on any other LLFF scene with similar pixel error (\eg room: $0.47$\,px, $1.19$\dB).
We do not know which property of the scene makes it this sensitive; fine repeated structure (fern fronds) is a plausible guess that we have not tested.
\Cref{fig:error_maps} shows its renders: the honest error is raised along edges across the whole image rather than in one region, as a small camera offset would produce. The practical lesson is that ``the poses are accurate'' is not a sufficient argument that an honest protocol is free, and that the pixel level error must be compared with the scene's sensitivity.

\subsection{AnySplat}
\label{sec:anysplat}
\emph{AnySplat}, a feedforward model, is below the honest per scene pipeline in every setting, refined or not, and does not improve with views ($17.40$ at 6 and $17.38$ at 9 LLFF views); its own poses are worse than VGGT's on Mip-NeRF 360 ($2.58°$ \vs $0.77°$ at 12 views).
Test pose refinement adds $0.6$ to $1.6$\dB to it, but since it ranks last either way, it gives no evidence that the protocol changes rankings for feedforward models, which we had predicted.
Its score also depends on the background colour that fills pixels no Gaussian covers: on Mip-NeRF 360, where test views see regions no training view covers, black instead of white gives $15.09$ instead of $13.33$\dB at 12 views, without changing the ranking.

\subsection{Test camera misregistration and renders}
\label{sec:misreg}
The reference test cameras use VGGT's mean focal length, and test pose refinement corrects only rotation and translation, so part of the cost could be a misregistered test camera.
Rescoring the 24 view runs with the test focal tuned jointly with the pose closes only $0.1$\dB of the gap ($1.78\to1.67$ with fixed and $0.52\to0.40$ with refined training poses; \cref{tab:misreg}), and running test pose refinement three times longer changes PSNR by at most $0.01$\dB.

\begin{table}[H]
  \centering
  \small
  \setlength{\tabcolsep}{4pt}
  \resizebox{\linewidth}{!}{\begin{tabular}{@{}l ccc@{}}
    \toprule
    Honest pose gap (dB), 360 24v, seed 0 & standard & 600 steps & pose + focal \\
    \midrule
    Training poses fixed   & 1.78 & 1.78 & 1.67 \\
    Training poses refined & 0.52 & 0.53 & 0.40 \\
    \bottomrule
  \end{tabular}}
  \caption{\textbf{How much of the gap is the test camera?} Rescoring saved runs with 3$\times$ longer pose only refinement, and with the test focal length tuned jointly with the pose (300 steps).
  The ``600 steps'' column is derived from the three seed rescore (\cref{tab:reeval_full}).}
  \label{tab:misreg}
\end{table}
\begin{figure}[H]
  \centering
  \includegraphics[width=\linewidth]{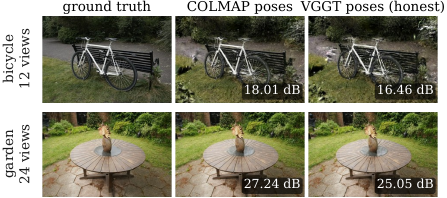}
  \caption{\textbf{Renders under COLMAP and honest VGGT poses}, both from the VGGT point cloud, no prior, test poses refined, seed 0, middle test view. At 12 views (bicycle) honest poses blur grass and bench; at 24 views (garden) the renders look equally sharp but differ by $2.2$\dB. Labels are single image PSNRs.}
  \label{fig:renders}
\end{figure}
The VGGT focal length differs from COLMAP's by $2.2\%$ on average; the tuned focal moves by only $0.2\%$ to $0.3\%$ on average (per image $-4.1\%$ to $+4.9\%$), and the largest gains are in room and kitchen ($+0.15$ to $+0.41$\dB). gsplat 1.5.3 gives no gradient for the intrinsics, so we tune the focal through the view matrix; a known $2\%$ focal error is recovered.
Further renders and flythrough videos of the latest runs (the median gap and largest gap scene of each dataset, chosen by a rule fixed before looking) are in the repository.

\section{Runtime and compute}
\label{sec:runtime}
\begin{table}[H]
  \centering
  \small
  \begin{tabular}{@{}l c cc@{}}
    \toprule
    & & \multicolumn{2}{c}{Training time, median (s)} \\
    \cmidrule(l){3-4}
    Dataset & Views & poses fixed & poses refined \\
    \midrule
    LLFF & 3 & 113 & 147 \\
         & 6 & 148 & 173 \\
         & 9 & 163 & 192 \\
    Mip-NeRF 360 & 12 & 163 & 263 \\
                 & 24 & 192 & 297 \\
    DTU & 3 & 88 & 126 \\
        & 6 & 89 & 136 \\
        & 9 & 98 & 150 \\
    \bottomrule
  \end{tabular}
  \caption{\textbf{Training time of our 3DGS pipeline} (10k iterations, gsplat 1.5.3), from the \texttt{train\_seconds} that each run logs, over the 1{,}339 timed runs of the last session (FSGS and AnySplat runs log no time) ($8\times$ RTX 4090, two runs per GPU at a time, so a dedicated GPU would be faster). ``poses refined'': training pose refinement. Pose perturbation runs included.}
  \label{tab:runtime}
\end{table}
\noindent Training time excludes scoring and test pose refinement; the logged wall time per run, including both, had a median of $2.9$ (DTU) to $5.9$\,min (split image audit) per part of that session.
The priors are cheap by comparison: timed afterwards on one RTX 4090 for six scene/view settings, VGGT-1B inference takes $0.14$\,s for 3 views, $0.35$ to $0.41$\,s for 9 to 12 and $0.99$\,s for 24 (peak memory $7.2$ to $9.9$\,GB), and Depth Anything V2 depth for all training views $0.11$ to $0.70$\,s, excluding model loading.
Not logged, and so not reported: COLMAP, FSGS and AnySplat run times, and DTU Chamfer scoring (CPU).
All experiments ran on rented $8\times$ RTX 4090 machines; no run needed more than one GPU or more than 24\,GB.

\section{Reproducibility}
{\raggedright
Code, splits, run scripts and every aggregated table are \iftoggle{cvprfinal}{at \url{https://github.com/KunalChavan245/3D-scene-reconstruction-from-few-images}}{in the anonymised code archive in the supplementary material, and will be made public}.
Each run stores its configuration, per image metrics before and after test pose refinement, test cameras and pose error in a \texttt{results.json}.\par}

\end{document}